\pdfoutput=1
\documentclass[10pt,twocolumn,letterpaper]{article}
\usepackage[T1]{fontenc}

\usepackage[pagenumbers]{cvpr}

\usepackage{cuted} 

\usepackage{currfile} 

\usepackage{caption} 
\usepackage{colortbl}
\usepackage{tabularx}
\usepackage{multirow}
\definecolor{tableheader}{RGB}{234,239,247}
\definecolor{tablehighlight}{RGB}{242,245,250}
\definecolor{tablevenue}{RGB}{180,45,45}

\usepackage{placeins}
\usepackage{needspace}

\definecolor{cvprblue}{rgb}{0.21,0.49,0.74}
\usepackage[pagebackref,breaklinks,colorlinks,allcolors=cvprblue,hypertexnames=false]{hyperref}

\title{FGSC-RSCIR: Fine-Grained Semantic Composition for Remote Sensing Composed Image Retrieval}

\author{
Shuhuai Wang\textsuperscript{*} \quad Zhi Cao\textsuperscript{*} \quad Songwei Pei\textsuperscript{\dag} \quad Bingfeng Liu \\
Yuanzhou Huang \quad Duo Chai \quad Qian Li \quad Shangguang Wang \\[2pt]
{\normalsize School of Computer Science (National Pilot Software Engineering School),}\\
{\normalsize Beijing University of Posts and Telecommunications, Beijing, China}\\
{\tt\footnotesize \{wangshuhuai, zhicao, peisongwei, bfliu, huangyuanzhou, chaiduo, li.qian, sgwang\}@bupt.edu.cn}
}

\begin{document}
\maketitle
\begin{abstract}
Remote Sensing Composed Image Retrieval (RSCIR) aims to retrieve target images using a reference image and a textual modification.
Compared with natural images, remote sensing images contain complex scenes with numerous small objects, requiring greater attention to fine-grained details. Existing methods struggle to preserve and compose these details according to textual modifications, while more targeted benchmarks are needed to assess such fine-grained capabilities. To address these challenges, we propose a novel Fine-Grained Semantic Composition Framework (FGSC-RSCIR) together with the Attribute-guided Remote-sensing Composed Image Retrieval (ARCIR) benchmark. Specifically, we first propose a Visual Detail Aggregation Module (VDAM) to enhance fine-grained visual representations via global and local feature aggregation for both reference and gallery images.
Subsequently, we propose a Text-Guided Composition Module (TGCM) to capture and compose details relevant to the requested modification via image editing and text-guided integration of reference and edited visual information. Finally, we construct ARCIR, a benchmark designed to evaluate fine-grained composed retrieval through object and attribute changes specified by textual modifications.
Extensive experiments on ARCIR, PatternCIR, and xView2-CIR demonstrate that FGSC-RSCIR substantially outperforms state-of-the-art methods. The ARCIR benchmark is available at \url{https://github.com/achcyano/FGSC-RSCIR}, where the code will also be released.
\end{abstract}

\begingroup
\renewcommand\thefootnote{}%
\begin{NoHyper}%
\footnotetext{\hspace{-1.8em}\textsuperscript{*}Equal contribution.\quad \textsuperscript{\dag}Corresponding author.}%
\end{NoHyper}%
\endgroup
\section{Introduction}
\label{sec:intro}

\begin{figure}[t]
    \centering
    \includegraphics[width=\linewidth]{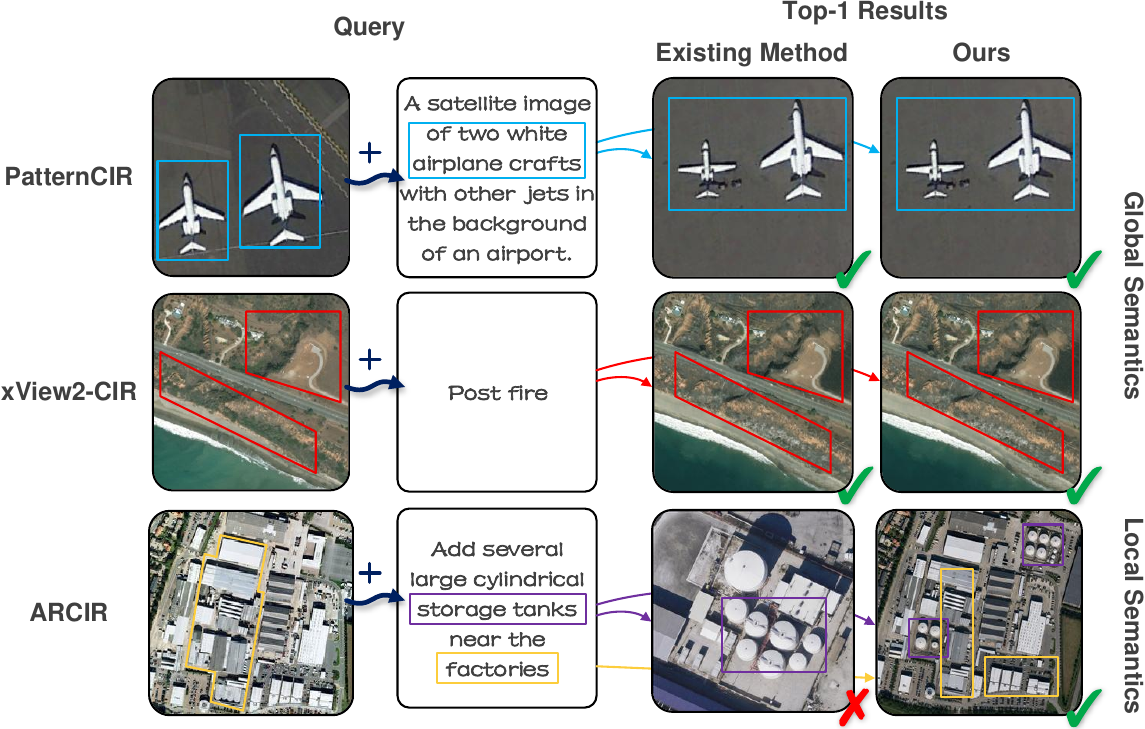}
    \caption{Remote sensing composed retrieval matches the requested local change while preserving scene context. The ARCIR example combines storage tanks with surrounding factories.}
    \label{fig:motivation}
\end{figure}

Satellite and aerial imagery supports land-use monitoring, urban planning, and disaster assessment. Remote sensing image--text retrieval enables natural-language access to these archives~\cite{rsicd,rsitmd,rs5m}. In practice, retrieving a modified scene requires specifying both the desired change and the context to preserve. Text queries must describe both, whereas image queries cannot explicitly indicate the desired change. Remote Sensing Composed Image Retrieval (RSCIR) addresses this need by combining reference images with textual modifications~\cite{tiscir,xview2cir}. Unlike natural images, remote sensing scenes contain small objects against complex backgrounds, where same-category candidates may differ only in object count, appearance, or spatial arrangement. For example, modifying airport surfaces requires preserving the airport context while matching surface characteristics.

Existing composed retrieval methods combine reference images and modification text using pretrained vision--language representations. Pic2Word and SEARLE map reference images to pseudo-words~\cite{pic2word,searle}, while Context-I2W makes this mapping instruction-dependent~\cite{contexti2w}. For remote sensing, TisCIR combines sequential projection learning with fine-grained reference attention~\cite{tiscir}. Other approaches employ language reasoning~\cite{cirevl,osrcir}, image--text embedding interpolation~\cite{gmixer}, or generated visual proxies~\cite{imagined_proxy,cig}. Despite advances, distinguishing subtle local changes while preserving global context remains challenging. Benchmarks, including PatternCIR and xView2-CIR, evaluate attribute-based composition and location-preserving retrieval under disaster-related changes, respectively~\cite{tiscir,xview2cir}. However, many modifications are coarse-grained and salient, often involving prominent scene changes or large regions. As illustrated in Figure~\ref{fig:motivation}, these benchmarks provide limited evaluation of fine-grained differences among similar candidates, such as changes in object attributes, appearance, quantity, and spatial arrangement. This limitation exposes weaknesses in existing methods: reference attention highlights relevant objects and attributes, but these details affect retrieval only when gallery features retain local evidence. Otherwise, candidates with similar global representations but different local details remain difficult to distinguish. Although fine-grained attention and patch aggregation offer potential solutions~\cite{fga_clip,resclip}, integrating modification-relevant details while preserving global context remains challenging. Moreover, edited images may introduce artifacts or alter unrelated regions, complicating the separation of information to preserve from content to modify.

To address these challenges, we propose a Fine-Grained Semantic Composition Framework (FGSC-RSCIR) and construct an Attribute-guided Remote-sensing Composed Image Retrieval (ARCIR) benchmark. FGSC-RSCIR comprises two complementary modules. The Visual Detail Aggregation Module (VDAM) selects informative patches through attention and semantic similarity, then fuses local and global features to enhance reference and gallery representations. The Text-Guided Composition Module (TGCM) integrates modification-relevant patches from reference and edited images according to textual instructions. TGCM generates a pseudo-word whose contextual representation complements the enhanced reference-image and direct-text representations for multimodal composition. To enable fine-grained evaluation, ARCIR pairs each real remote-sensing reference image with five independently edited targets, collectively covering six modification types. Targets sharing a reference but differing in modifications serve as challenging gallery alternatives, requiring models to distinguish subtle local changes rather than rely solely on global scene similarity. Extensive experiments on ARCIR, PatternCIR, and xView2-CIR demonstrate the effectiveness of FGSC-RSCIR. We also adapt multiple existing composed image retrieval methods to ARCIR, enabling systematic comparisons and providing a benchmark for evaluating their transfer to remote sensing. Our contributions are summarized as follows:

\begin{itemize}
    \item We propose FGSC-RSCIR to integrate fine-grained visual representations with instruction-guided composition for remote sensing composed image retrieval.
    \item We develop VDAM to enrich reference and gallery features with local details, and TGCM to integrate modification-relevant evidence from reference and edited images through a text-guided adapter.
    \item We construct ARCIR, adapt existing composed image retrieval methods to it, and evaluate FGSC-RSCIR on three complementary benchmarks, analyzing retrieval accuracy, component contributions, editing backends, and gallery expansion.
\end{itemize}
\section{Related Work}
\begin{figure*}[t]
    \centering
    \includegraphics[width=\linewidth]{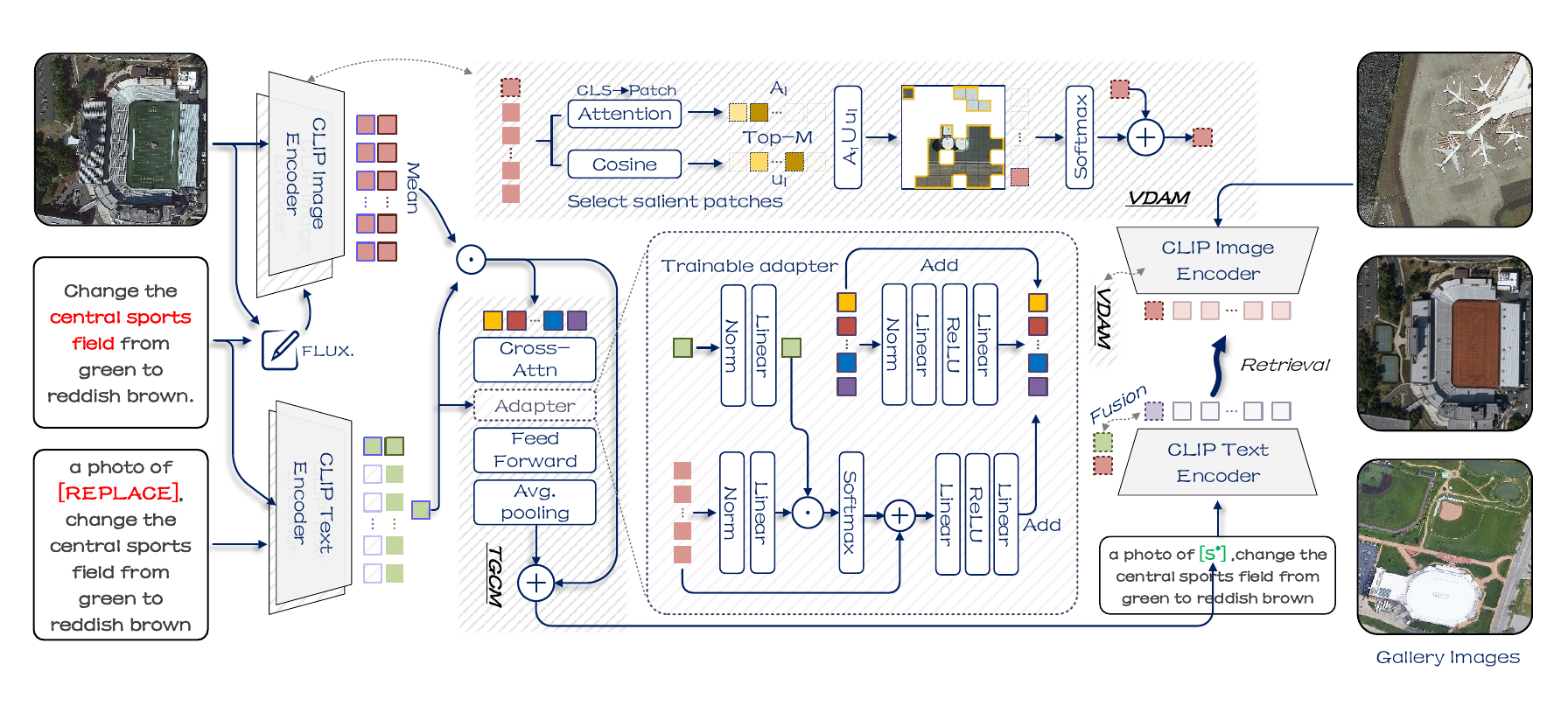}
    \caption{Fine-grained features complement edit-guided context.
    The VDAM module uses the image pathway shown in the upper inset for reference and gallery encoding.
    The complete TGCM module maps reference/edit tokens and the text condition to a pseudo-word.
    The central inset details the trainable adapter inside TGCM.
    The pseudo-word is encoded with the modification text before normalized query fusion and retrieval.}
    \label{fig:framework}
\end{figure*}
\label{sec:related_work}

\paragraph{Composed image retrieval.}
Composed image retrieval (CIR) retrieves images by combining reference images with natural-language modifications. Supervised methods learn image-text composition from annotated triplets, with TIRG using gated residual fusion~\cite{tirg}. This formulation models compositional interactions but relies on annotated triplets and may generalize poorly to unseen combinations of visual attributes and textual edits. Zero-shot methods exploit pretrained vision-language models: Pic2Word and SEARLE map reference images into pseudo-words~\cite{pic2word,searle}, LinCIR learns from text supervision~\cite{lincir}, and Context-I2W conditions image-to-word mapping on modification instructions~\cite{contexti2w}. Other approaches incorporate external knowledge~\cite{keds}, feature interpolation and re-ranking~\cite{gmixer}, or latent target prediction~\cite{predicir}. CIReVL, LDRE, and OSrCIR employ language or multimodal reasoning to construct target descriptions~\cite{cirevl,ldre,osrcir}, while Imagine and Seek and CIG leverage generated images to enrich representations~\cite{imagined_proxy,cig}. InstructPix2Pix explores instruction-guided image editing~\cite{instructpix2pix}. For fine-grained composition, locally bounded features capture regional interactions~\cite{locally_bounded}, target-guided learning integrates global and local attributes~\cite{tgcir}, and FTI4CIR separates subjects from attributes~\cite{fti4cir}. Visual Delta Generator reduces annotation costs through modification description generation~\cite{visual_delta}. Overall, CIR has evolved from global feature composition toward instruction-aware reasoning and fine-grained interaction, providing a foundation for remote sensing applications.

\paragraph{Remote sensing composed image retrieval.}
Compared with general CIR, research on remote sensing composed image retrieval (RSCIR) remains relatively limited. PatternCIR provides image-text-image triplets with natural-language modifications, while TisCIR combines sequential projection learning with fine-grained reference attention~\cite{tiscir}. xView2-CIR further explores reference-conditioned retrieval under disaster-related scene changes~\cite{xview2cir}. Recent studies also investigate fine-grained attention and intermediate-layer localization to capture local visual details~\cite{fga_clip,resclip}. Despite these advances, existing RSCIR benchmarks remain limited in their coverage of diverse remote sensing scenarios and fine-grained semantic modifications, highlighting the need for more comprehensive evaluation data. Meanwhile, the complex spatial layouts and densely distributed objects in remote sensing images pose additional challenges for distinguishing subtle visual changes. These challenges motivate us to develop a new fine-grained RSCIR dataset and a unified retrieval framework that jointly captures global semantic relationships and fine-grained visual differences between reference images, textual modifications, and target images.
\begin{table*}[t]
\centering
\caption{Main retrieval results (\%). Seven baselines are compared with FGSC-RSCIR using the default FLUX.2-klein-9B editor (shaded row). Bold marks the highest score per metric and dataset, including ties.}
\label{tab:cirr_results}
\scriptsize\fontencoding{OT1}\fontfamily{cmr}\selectfont
\setlength{\tabcolsep}{1.10pt}
\renewcommand{\arraystretch}{1.12}
\begin{tabularx}{\textwidth}{@{}>{\raggedright\arraybackslash}X*{18}{r}@{}}
\toprule
 & \multicolumn{6}{c}{\textbf{ARCIR}} & \multicolumn{6}{c}{\textbf{PatternCIR}} & \multicolumn{6}{c}{\textbf{xView2-CIR}} \\
\cmidrule(lr){2-7}\cmidrule(lr){8-13}\cmidrule(l){14-19}
\rowcolor{tableheader}
\cellcolor{white}\multirow{-2}{*}{\textbf{Method}} & R@1 & R@5 & R@10 & R@20 & R@50 & MRR & R@1 & R@5 & R@10 & R@20 & R@50 & MRR & R@1 & R@5 & R@10 & R@20 & R@50 & MRR \\
\midrule
Pic2Word \textcolor{tablevenue}{(CVPR'23)} & 5.10 & 18.40 & 30.20 & 46.10 & 73.10 & 13.54 & 7.30 & 21.40 & 30.43 & 42.99 & 65.94 & 15.18 & 17.18 & 37.11 & 48.45 & 61.17 & 77.32 & 27.47 \\
SEARLE-XL \textcolor{tablevenue}{(ICCV'23)} & 5.90 & 16.10 & 29.70 & 46.10 & 72.20 & 13.42 & 6.28 & 18.41 & 27.03 & 39.17 & 62.84 & 13.56 & 15.12 & 35.05 & 45.70 & 54.30 & 72.51 & 25.20 \\
Context-I2W \textcolor{tablevenue}{(AAAI'24)}~\cite{contexti2w} & 8.60 & 26.00 & 39.40 & 54.30 & 77.90 & 18.48 & 8.51 & 24.27 & 34.18 & 48.81 & 71.42 & 17.38 & 15.46 & 32.30 & 45.02 & 58.42 & 74.57 & 24.82 \\
LinCIR \textcolor{tablevenue}{(CVPR'24)} & 4.50 & 16.10 & 27.80 & 44.60 & 74.40 & 12.40 & 6.54 & 18.41 & 26.92 & 39.21 & 63.89 & 13.79 & 9.28 & 24.05 & 36.43 & 53.26 & 74.23 & 18.62 \\
TisCIR \textcolor{tablevenue}{(IJCAI'25)} & 1.90 & 8.30 & 17.00 & 29.60 & 56.80 & 7.17 & 7.83 & 21.10 & 31.57 & 44.50 & 67.03 & 15.83 & 1.37 & 6.53 & 14.09 & 25.77 & 49.83 & 6.15 \\
OSrCIR \textcolor{tablevenue}{(CVPR'25)} & 2.50 & 9.50 & 16.70 & 29.20 & 56.20 & 7.97 & 4.08 & 11.57 & 18.87 & 30.25 & 51.42 & 9.43 & 4.47 & 13.40 & 21.99 & 32.30 & 60.14 & 11.07 \\
G-MIXER \textcolor{tablevenue}{(CVPR'26)} & 16.40 & 43.20 & 58.50 & 75.30 & 92.70 & 29.82 & 3.67 & 13.23 & 21.89 & 36.56 & 62.65 & 10.17 & 7.56 & 23.71 & 34.36 & 46.74 & 67.70 & 16.59 \\
\midrule
\rowcolor{tablehighlight}
\textbf{Ours} / FLUX.2-klein-9B & \textbf{22.80} & \textbf{56.20} & \textbf{70.20} & \textbf{81.40} & \textbf{94.20} & \textbf{37.71} & \textbf{12.40} & \textbf{31.57} & \textbf{44.73} & \textbf{58.90} & \textbf{81.40} & \textbf{22.79} & \textbf{26.46} & \textbf{48.45} & \textbf{54.98} & \textbf{68.73} & \textbf{82.82} & \textbf{37.45} \\
\bottomrule
\end{tabularx}
\end{table*}

\section{Method}
\label{sec:method}

\label{sec:notation}
The overall architecture of FGSC-RSCIR is illustrated in
\cref{fig:framework}.
Given a reference image $I_r$ and modification text $T$, we rank non-reference images in a gallery $\mathcal G$.
Built upon a frozen CLIP backbone~\cite{clip}, FGSC-RSCIR employs the Visual Detail Aggregation Module (VDAM) to enrich reference and gallery representations with local visual details.
The Text-Guided Composition Module (TGCM) integrates modification-relevant evidence from reference and edited images through a text-guided adapter. It produces a visual pseudo-word whose contextual encoding complements the VDAM-enhanced reference feature and the direct-text feature. Thus, VDAM preserves discriminative visual details, while TGCM determines how those details contribute to the requested composition.

\subsection{Visual Detail Aggregation Module}
\label{sec:fgve}

To enrich CLIP image representations with fine-grained object and attribute details, VDAM builds on the patch aggregation strategy of FGA-CLIP~\cite{fga_clip} to combine local patches with global features.
We apply this enhancement to both reference and gallery images.

For an image $I$, the frozen CLIP ViT encoder~\cite{vit} provides the final visual token sequence $P(I)\in\mathbb R^{(L+1)\times d_v}$ before the output LayerNorm and visual projection, including one CLS token and $L$ patch tokens.
To exploit the localization cues retained in intermediate CLIP layers~\cite{resclip}, we compute patch-selection scores at block $\ell$ and aggregate the corresponding final-layer projected features.
For patch $p$, the attention and cosine-similarity responses are
\begin{equation}
    a_p=\frac{1}{H}\sum_{h=1}^{H}A^{\ell,h}_{0,p},
    \quad
    u_p=\operatorname{cos}(h^{\ell}_0,h^{\ell}_p),
    \label{eq:patch-responses}
\end{equation}
where $A^{\ell,h}_{0,p}$ is head $h$'s CLS-to-patch attention, $h^{\ell}_0,h^{\ell}_p$ are the intermediate CLS and patch states, and $\operatorname{cos}$ denotes cosine similarity.
Each response supplies its top $M$ patch indices, where $M=\max(1,\operatorname{round}(\eta L))$.
We concatenate the two top-$M$ index lists to build the pooling sequence $J$; an index selected by both streams contributes to both lists.

Let $v_{b,p}$ be image $b$'s final-layer token after CLIP's visual output LayerNorm and projection.
Let $J_{b,k}$ index the patch descriptors retained from both responses and $K_J$ denote their number.
For each score stream $s\in\{a,u\}$, we normalize over these descriptors to obtain the pooling weights,
\begin{equation}
    w^s_{b,k}=\operatorname{softmax}_{k}\bigl(s_{b,J_{b,k}}\bigr).
    \label{eq:patch-weights}
\end{equation}
The attention and cosine scores weight the local evidence according to visual salience and semantic agreement, respectively.
We average their weighted sums to obtain the local representation,
\begin{equation}
    v_b^{\mathrm{loc}}=\frac12\sum_{k=1}^{K_J}
        \bigl(w^a_{b,k}+w^u_{b,k}\bigr)v_{b,J_{b,k}}.
    \label{eq:local-pooling}
\end{equation}
We then fuse this local representation with the global CLS feature,
\begin{equation}
    g_b=\mathcal N\bigl(\alpha v_{b,0}
                       +(1-\alpha)v_b^{\mathrm{loc}}\bigr),
    \label{eq:fgve}
\end{equation}
where $\mathcal N(x)=x/\lVert x\rVert_2$ denotes $\ell_2$ normalization.
We use $\ell=18$ and analyze layer sensitivity in \cref{sec:fga_depth}.
The same aggregation produces the reference feature $r$ and gallery features $g_j$.
While VDAM selects details from the visual input, TGCM uses the modification text to guide their composition.

\subsection{Text-Guided Composition Module}
\label{sec:tgcc}

Inspired by Context-I2W's context-dependent image-to-word mapping~\cite{contexti2w}, we propose TGCM to compose fine-grained visual details relevant to the modification text.
TGCM combines a joint reference/edit visual context with a text-guided adapter to encode the requested objects and attributes into a pseudo-word.

An off-the-shelf editor generates a visual hypothesis $I_e$ of the requested change from $I_r$ and $T$.
We average their standard CLIP token sequences to obtain $P_m=(P(I_r)+P(I_e))/2$, retaining both the CLS token and patch tokens. This token-level context is distinct from the VDAM-enhanced global retrieval features. In the editing-free configuration, we use $P_m=P(I_r)$ so that TGCM composes reference evidence with the instruction.
To condition this visual context on the requested details, we use the frozen CLIP text encoder $E_T$ to encode a prompt $X_0(T)$ of the form ``a photo of [REPLACE], $T$''.
Its projected text feature modulates each midpoint token as
\begin{equation}
    h=W_c E_T(X_0(T)),
    \qquad
    x_p=W_R P_{m,p}\odot h,
    \label{eq:condition}
\end{equation}
where $W_c$ and $W_R$ are the text projection and visual selector, and $\odot$ denotes element-wise multiplication.
This interaction conditions both the global token $x_0$ and the patch sequence $X_p=(x_1,\ldots,x_L)$ on the modification before local extraction.

A bank of $K$ context latents $Z_0$ aggregates the conditioned patches through $D$ blocks of cross-attention, adapter refinement, and feed-forward updates.
Let $Z_i^a$ denote the latents after the cross-attention residual in block $i$.
The adapter refines these latents as
\begin{equation}
    Z_i^t=Z_i^a+\operatorname{Adapter}_i(Z_i^a,X_p,h).
    \label{eq:context-block}
\end{equation}
The block output is $Z_i=Z_i^t+\operatorname{FF}_i(Z_i^t)$.

Within the adapter, a general residual $R_i(Z)$ adjusts the latents, while a text-guided local residual $U_i$ supplies details relevant to the current modification.
We project the text condition and patch tokens into a shared $d_b$-dimensional space, yielding a text query $q_i^t$ and patch keys $k_{i,p}$.
Their agreement determines the patch weights,
\begin{equation}
    \omega_{i,p}=\operatorname{softmax}_{p}
        \!\left(\frac{(q_i^t)^\top k_{i,p}}{\tau_t\sqrt{d_b}}\right),
    \label{eq:text-local-pooling}
\end{equation}
where $\tau_t$ is the pooling temperature.
The weighted patch feature $u_i=\sum_p\omega_{i,p}x_p$ is mapped to the gated local residual $U_i$.
The adapter combines the latent adjustment and text-guided local evidence as
\begin{equation}
    \operatorname{Adapter}_i(Z,X_p,h)
        =R_i(Z)+\mathbf 1_K U_i^\top.
    \label{eq:tgrt}
\end{equation}
Here $\mathbf 1_K$ broadcasts the local update to the $K$ latents.

After the final block, output LayerNorm and average pooling yield the local feature $\bar z$.
The global token and the aggregated local details pass through separate projection pathways $F_g,F_l$ to form a pseudo-word,
\begin{equation}
    s^\star=F_g(x_0)+\tanh(\gamma)F_l(\bar z),
    \label{eq:pseudo-word}
\end{equation}
where $\gamma$ controls the local contribution.
Replacing the slot in $X_0(T)$ with $s^\star$ gives $X_\star(T)$, which retains the original modification alongside the visual pseudo-word.
Its normalized encoding, $c=\mathcal N(E_T(X_\star(T)))$, carries this text-guided fine-grained evidence into query composition.
The general residual path adjusts the context latents, whereas the text-guided local path supplies modification-relevant patch evidence. Both operate inside TGCM; the direct-text representation remains a separate input to the final query fusion.

\subsection{Training and Inference}
\label{sec:training}

To learn text-guided fine-grained representations for remote-sensing images, we train the adapter on RSITMD image--caption pairs~\cite{rsitmd}, without CIR triplet supervision.
CLIP and the pretrained Context-I2W mapping parameters remain frozen.
During training, we replace the caption phrase matching the image label with a placeholder to condition pseudo-word mapping.
Inserting this pseudo-word into ``a photo of'' yields a normalized text feature $z_i$, which we align with the normalized CLIP image feature $v_i$.

Let $S_{ij}=\rho v_i^\top z_j$, where $\rho$ is CLIP's frozen logit scale, and let $\mathcal P_i$ contain the positive text positions for image $i$ in a batch of $n$ pairs.
The image-to-text objective is
\begin{equation}
    \mathcal L_{I\to T}
    =-\frac1n\sum_{i=1}^{n}
        \log\frac{\sum_{j\in\mathcal P_i}\exp(S_{ij})}
                  {\sum_{j=1}^{n}\exp(S_{ij})}.
    \label{eq:contrastive-loss}
\end{equation}
The training loss averages this objective and its text-to-image counterpart computed from $S^\top$, with positive correspondences transposed accordingly.
We train the adapter in two stages.
First, we optimize its general residual path with paired positives $\mathcal P_i=\{i\}$.
We then initialize from this model, freeze the general path, and train the text-guided local path with same-image captions in the batch as positives.
The model is selected on an image-disjoint validation split drawn from the RSITMD training set and remains fixed during CIR inference.

At inference, we combine the VDAM reference feature $r$ with the direct text feature $t=\mathcal N(E_T(T))$, then incorporate the TGCM context feature $c$,
\begin{equation}
    q=\mathcal N\bigl(\mathcal N(r+t)+c\bigr).
    \label{eq:query}
\end{equation}
The reference--text representation preserves visual detail and the requested modification, while $c$ contributes text-guided context.
We rank non-reference gallery images by cosine similarity $s_j=q^\top g_j$.

\section{Experiments}
\label{sec:experiments}
\setcounter{dbltopnumber}{3}

\subsection{Datasets and Evaluation Metrics}
\label{sec:exp_setup}
\label{sec:implementation}
We evaluate on ARCIR, PatternCIR~\cite{tiscir}, and xView2-CIR~\cite{xview2cir}. ARCIR and PatternCIR assess object and attribute modifications, whereas xView2-CIR requires the reference location in a requested post-disaster state. Each query ranks the full gallery after excluding its reference. We report Recall and mean reciprocal rank (MRR) from the same target ranks; group analyses use within-group MRR. Each instruction has one designated target; related edits of the same reference remain distractors. ARCIR contains 1,000 queries over 1,200 images, PatternCIR contains 2,645 queries over 2,564 images, and xView2-CIR contains 291 queries over 582 images.

\subsection{Implementation Details}
CLIP ViT-L/14~\cite{clip} and the pretrained Context-I2W mapper~\cite{contexti2w} remain frozen. The adapter learns from RSITMD image--caption pairs~\cite{rsitmd} using the staged procedure in Section~\ref{sec:training}, without CIR triplet supervision. Checkpoint selection uses an image-disjoint validation split from RSITMD training data. FLUX.2-klein-9B~\cite{fluxklein} is the default editor. VDAM uses layer 18 for patch selection, with a retained-patch fraction of $\eta=0.10$ and fusion weight $\alpha=0.5$. All main-result scores use the editing-enabled configuration.

\begin{table*}[t]
\centering
\caption{Component ablation (\%). The text-only and image-only CLIP rows are independent baselines. Subsequent rows progressively add operations to the image-based configuration; the shaded row is the full model.}
\label{tab:ablation}
\scriptsize\fontencoding{OT1}\fontfamily{cmr}\selectfont
\setlength{\tabcolsep}{1.10pt}
\renewcommand{\arraystretch}{1.12}
\begin{tabularx}{\textwidth}{@{}>{\raggedright\arraybackslash}X*{18}{r}@{}}
\toprule
 & \multicolumn{6}{c}{\textbf{ARCIR}} & \multicolumn{6}{c}{\textbf{PatternCIR}} & \multicolumn{6}{c}{\textbf{xView2-CIR}} \\
\cmidrule(lr){2-7}\cmidrule(lr){8-13}\cmidrule(l){14-19}
\rowcolor{tableheader}
\cellcolor{white}\multirow{-2}{*}{\textbf{Method}} & R@1 & R@5 & R@10 & R@20 & R@50 & MRR & R@1 & R@5 & R@10 & R@20 & R@50 & MRR & R@1 & R@5 & R@10 & R@20 & R@50 & MRR \\
\midrule
CLIP text only & 1.20 & 6.20 & 11.50 & 21.20 & 45.40 & 5.41 & 4.99 & 15.12 & 22.80 & 33.91 & 57.47 & 11.25 & 1.03 & 5.50 & 11.68 & 18.90 & 41.58 & 5.18 \\
CLIP image only & 10.50 & 37.40 & 54.40 & 69.90 & 86.70 & 23.81 & 8.43 & 24.80 & 35.01 & 47.22 & 69.60 & 17.47 & 11.00 & 21.31 & 29.90 & 37.11 & 55.67 & 17.44 \\
\midrule
+ Gallery VDAM & 12.30 & 43.00 & 57.40 & 72.70 & 89.10 & 26.65 & 8.62 & 25.78 & 34.90 & 47.45 & 70.85 & 17.68 & 11.34 & 23.37 & 29.55 & 40.21 & 61.17 & 18.05 \\
+ Ref.-only TGCM & 14.60 & 46.60 & 61.00 & 77.30 & 90.90 & 29.31 & 10.40 & 29.72 & 41.44 & 55.35 & 77.66 & 20.57 & 20.62 & 36.43 & 44.67 & 55.67 & 71.48 & 28.79 \\
+ Direct text branch & 17.70 & 46.70 & 63.50 & 77.00 & 92.00 & 32.02 & 11.34 & 30.81 & 43.86 & 58.19 & 79.85 & 21.87 & 23.71 & 42.96 & 51.20 & 61.17 & 76.63 & 33.69 \\
+ Image editor & 19.60 & 49.50 & 65.20 & 78.80 & 92.90 & 34.08 & 11.87 & 30.47 & 43.74 & 58.03 & 80.26 & 22.09 & 25.09 & 45.36 & 54.64 & 67.35 & 81.44 & 35.52 \\
\rowcolor{tablehighlight}
\textbf{+ Ref. VDAM (full)} & \textbf{22.80} & \textbf{56.20} & \textbf{70.20} & \textbf{81.40} & \textbf{94.20} & \textbf{37.71} & \textbf{12.40} & \textbf{31.57} & \textbf{44.73} & \textbf{58.90} & \textbf{81.40} & \textbf{22.79} & \textbf{26.46} & \textbf{48.45} & \textbf{54.98} & \textbf{68.73} & \textbf{82.82} & \textbf{37.45} \\
\bottomrule
\end{tabularx}
\end{table*}

\begin{figure*}[t]
    \centering
    \includegraphics[width=\textwidth]{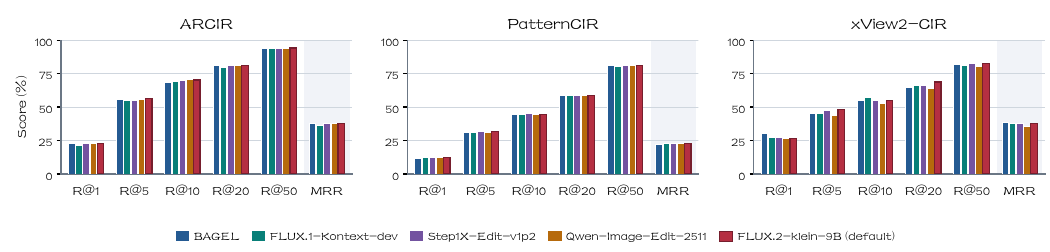}
    \caption{Comparison of five image editors within FGSC-RSCIR on three benchmarks. Bars report all six retrieval metrics (\%) with a common 0--100 scale; the shaded group denotes MRR. FLUX.2-klein-9B is the default editor used in Table~\ref{tab:cirr_results}.}
    \label{fig:editor_comparison}
\end{figure*}

\subsection{Compared Methods}
\label{sec:compared_methods}
We compare with Pic2Word~\cite{pic2word}, SEARLE-XL~\cite{searle}, Context-I2W~\cite{contexti2w}, LinCIR~\cite{lincir}, TisCIR~\cite{tiscir}, OSrCIR~\cite{osrcir}, and G-MIXER~\cite{gmixer}. These cover pseudo-word mapping, text-conditioned composition, remote sensing attention, language reasoning, and embedding interpolation with re-ranking. 

\subsection{Main Results}
\label{sec:main_results}
Table~\ref{tab:cirr_results} shows that FGSC-RSCIR consistently leads the compared methods in Recall and MRR across the benchmarks. Its advantage extends from the first retrieved candidate to broader shortlists, indicating both more accurate target identification and better ranking. The trend supports combining visual detail with instruction-guided composition.

The proposed modules address complementary sources of error. VDAM exposes local object and attribute differences in both reference and gallery features, helping separate candidates that share a scene category. TGCM then conditions reference/edit patch evidence on the requested change, so the composed representation can emphasize relevant details while retaining reference context. The direct-text branch preserves the original instruction alongside this contextual feature. Together, these operations offer an explanation for the gains over reference-to-word mapping, target-description reasoning, and global embedding interpolation. The following ablation examines these contributions. This distinction matters when a candidate matches the broad scene but misses the requested local change. Enhancing gallery features makes such differences available to the similarity comparison, while text-guided composition indicates which differences should influence the query.

\begin{figure*}[t]
    \centering
    \includegraphics[width=\linewidth]{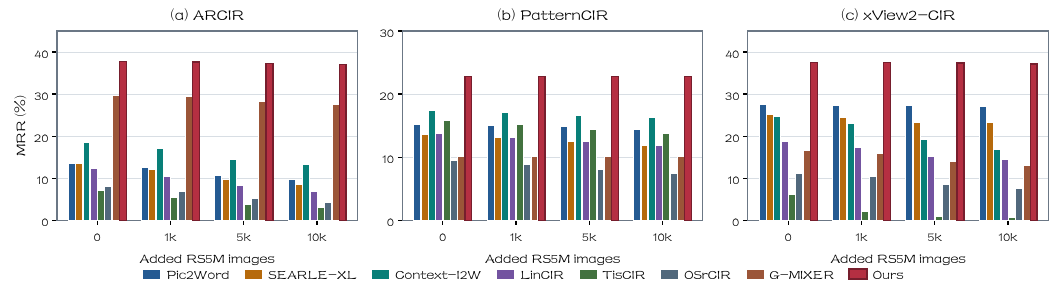}
    \caption{FGSC-RSCIR maintains higher MRR as the gallery expands. Bars compare our default configuration and seven baselines on the three benchmarks. Each group corresponds to one expansion scale; 0 denotes the original gallery. The original queries and targets are retained while RS5M distractors enlarge the candidate set.}
    \label{fig:gallery_expansion}
\end{figure*}

\begin{figure*}[t]
    \centering
    \includegraphics[width=\textwidth]{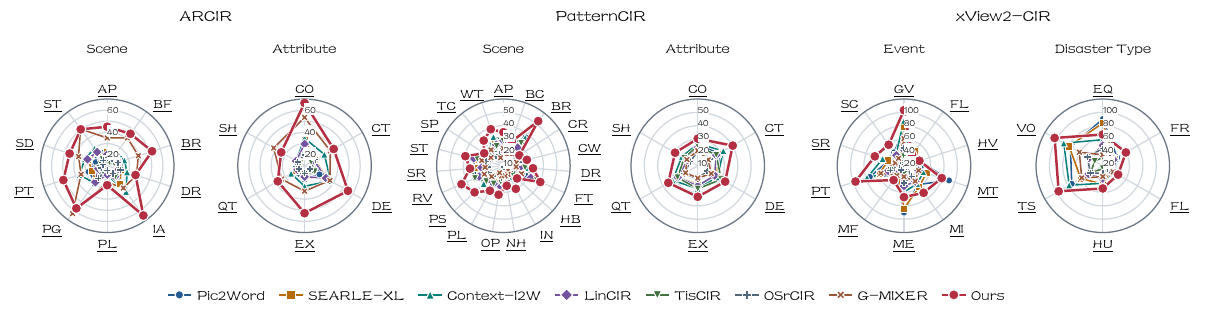}
    \caption{MRR (\%) by scene, attribute, event, and disaster type. Each spoke represents one group. The red curve with circular markers denotes our default method. The outer rings are 60\%, 50\%, and 100\% on ARCIR, PatternCIR, and xView2-CIR, respectively. Scene and event spokes denote dataset groups; attribute spokes cover color, context, density, existence, quantity, and shape.}
    \label{fig:radar_groups}
\end{figure*}

\begin{figure}[b]
    \centering
    \includegraphics[width=\linewidth]{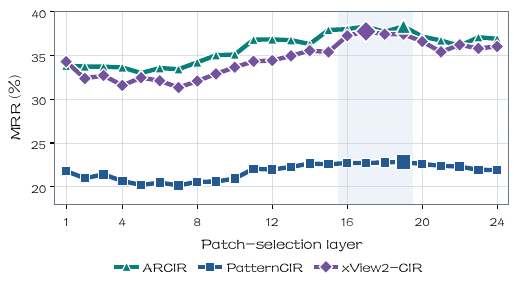}
    \caption{VDAM layer analysis on the three benchmarks. Larger markers indicate each dataset's MRR peak. The shaded band marks the shared near-optimal range of layers 16--19.}
    \label{fig:fga_depth}
\end{figure}

\begin{figure*}[t]
    \centering
    \includegraphics[width=\linewidth]{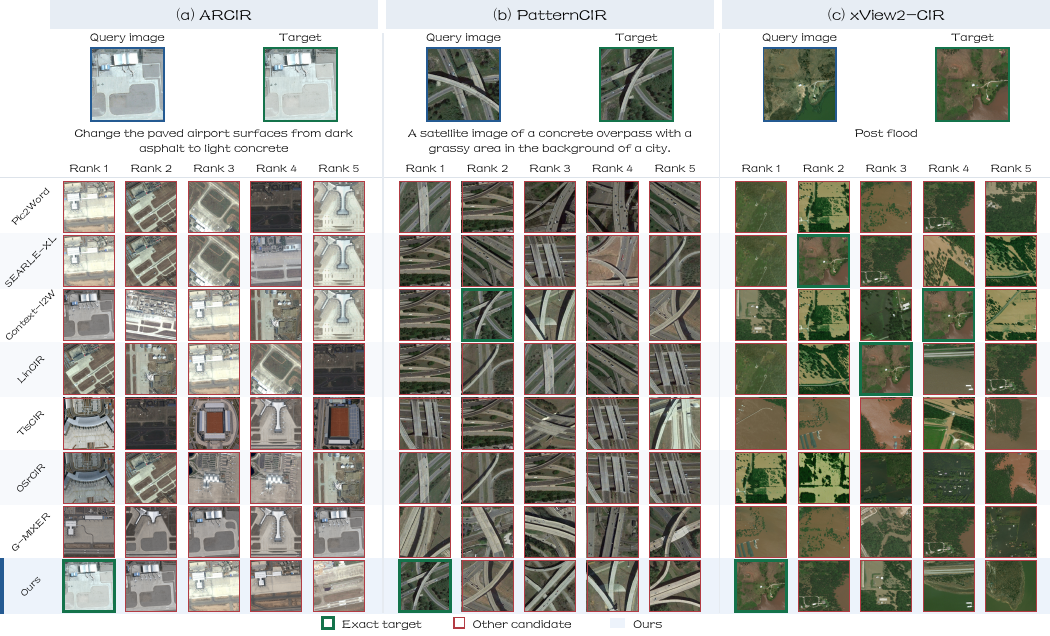}
    \caption{Ours retrieves targets missed by some competing methods. Left to right: ARCIR, PatternCIR, and xView2-CIR. Each panel shows the query image, query text, separately marked target, and native Top5 from seven baselines and ours. Green marks exact targets and red marks other candidates. Baselines that also retrieve the target remain visible.}
    \label{fig:qualitative_success}
\end{figure*}

\subsection{Ablation Analysis}
\label{sec:component_ablation}
Table~\ref{tab:ablation} shows a consistent upward MRR trend in the cumulative ablation. Image-only and text-only baselines cannot fully specify the composed target. Gallery VDAM improves candidate representations by retaining local differences between globally similar scenes. Reference-only TGCM then uses the instruction to aggregate relevant reference evidence into a contextual pseudo-word, improving retrieval without an edited image.

The direct-text branch further improves MRR by preserving the instruction alongside the contextual feature. Adding the editor supplies TGCM with a visual hypothesis of the requested change; reference VDAM completes the enhancement of both retrieval sides. These gains support the complementary roles of detail preservation and text-guided composition. The adapter, direct-text feature, and editor are operations within the framework, rather than additional standalone modules. Editing does not improve every individual Recall entry, so its benefit is an overall ranking trend rather than a uniform gain at every cutoff. Because the operations are added cumulatively, their gains describe contributions within an increasingly complete pipeline. They should not be interpreted as independent effects: improved composition is most useful when candidate representations also preserve the details needed to distinguish targets.

\subsection{Analysis of Image Editors}
\label{sec:editor_analysis}
Figure~\ref{fig:editor_comparison} compares BAGEL~\cite{bagel}, FLUX.2-klein-9B~\cite{fluxklein}, FLUX.1-Kontext-dev~\cite{fluxkontext}, Step1X-Edit-v1p2~\cite{step1x}, and Qwen-Image-Edit-2511~\cite{qwenimage}. All tested editors retain strong retrieval performance, although the best backend varies across datasets and metrics. TGCM combines edited context with reference evidence under text guidance, and the query also retains reference and direct-text features. This complementary design reduces dependence on a particular editor. The results support backend flexibility, not exact equivalence; FLUX.2-klein-9B remains a competitive default. Reference evidence provides an anchor when generated content changes unrelated regions, and the direct-text feature keeps the requested modification explicit. This gives a plausible explanation for the stable overall performance despite differences in the visual hypotheses supplied by different editors.

\subsection{VDAM Layer Analysis}
\label{sec:fga_depth}
Figure~\ref{fig:fga_depth} varies the layer supplying patch-selection responses while retaining final-layer descriptors for pooling. Stronger results cluster around layers 16--19; layer 18 is a shared near-optimal setting rather than every dataset's individual peak. ResCLIP~\cite{resclip} motivates intermediate-layer localization cues. For VDAM, these cues can help separate relevant object regions from surrounding context, while final-layer descriptors preserve retrieval alignment. This interpretation explains the distinction between selection depth and descriptor depth; our sweep supports the particular layer choice.

\subsection{Accuracy--Efficiency Trade-off}
\label{sec:runtime}
\par\medskip\noindent
\begin{minipage}{\linewidth}
\centering
\captionof{table}{Total inference time over each test set (seconds), with and without the default image editor.}
\label{tab:runtime}
\scriptsize
\setlength{\tabcolsep}{3pt}
\renewcommand{\arraystretch}{1.08}
\begin{tabularx}{\linewidth}{@{}>{\raggedright\arraybackslash}Xrrr@{}}
\toprule
Method & ARCIR & PatternCIR & xView2-CIR \\
\midrule
Pic2Word & 19.97 & 26.56 & 17.17 \\
SEARLE-XL & 22.40 & 42.61 & 13.28 \\
Context-I2W & 23.84 & 46.64 & 13.95 \\
LinCIR & 8.84 & 14.65 & 6.36 \\
TisCIR & 8.43 & 15.80 & 5.85 \\
OSrCIR & 11366.00 & 28316.00 & 4177.00 \\
G-MIXER & 1014.14 & 2985.09 & 416.73 \\
\rowcolor{tablehighlight}
Ours (w/o Editor) & 27.93 & 61.40 & 15.28 \\
\rowcolor{tablehighlight}
Ours (FLUX.2-klein-9B) & 2679.23 & 3751.05 & 2350.47 \\
\bottomrule
\end{tabularx}
\end{minipage}\par\medskip
Table~\ref{tab:runtime} reports whole-test-set totals; comparisons therefore concern methods within each dataset. Disabling editing substantially reduces runtime, while reference-conditioned TGCM still enables effective composition. When accuracy is prioritized, edited context improves the overall ranking trend. The default editing-enabled pipeline remains faster than OSrCIR on all three benchmarks, though lightweight mapping methods and G-MIXER are faster. The framework thus offers a practical trade-off between responsiveness and richer visual evidence. The editing-free option retains instruction-guided composition instead of reverting to image-only retrieval. Its usefulness therefore comes from preserving the central retrieval mechanism while removing the need to generate a visual hypothesis for each query.

\subsection{Gallery Expansion}
\label{sec:gallery_expansion}
Figure~\ref{fig:gallery_expansion} adds nested sets of RS5M distractors~\cite{rs5m}, keeping queries, original targets, reference exclusion, and original-gallery representations fixed. FGSC-RSCIR retains the leading MRR at every evaluated scale. Additional distractors make fine-grained discrimination more important: VDAM preserves local differences in reference and gallery features, while TGCM focuses composition on the requested modification. This complementary design is consistent with the sustained ranking advantage.

\subsection{Scene and Attribute Analysis}
\label{sec:exp_groups}
Figure~\ref{fig:radar_groups} shows leading MRR across most scene and modification groups, including all PatternCIR attribute groups. Local features retain surface evidence for color changes and object evidence for quantity, existence, or density changes; TGCM selects evidence relevant to each instruction. Context and disaster-related queries additionally require reference identity, which the reference branch helps preserve alongside edited context. These complementary roles explain the broad advantage across groups. Some groups still favor a baseline, so the evidence supports broad rather than universal superiority.

\subsection{Qualitative Retrieval}
\label{sec:qualitative_retrieval}
Figure~\ref{fig:qualitative_success} shows ARCIR surface changes, PatternCIR scene-context modifications, and xView2-CIR location-preserving flood retrieval. In the ARCIR example, several retrieved airports share the scene type but show different pavement colors. The examples illustrate the intended combination of VDAM's local discrimination and TGCM's instruction-guided composition. Retaining reference evidence helps preserve the scene while edited context represents the requested change. Some baselines also retrieve the exact target among their top five candidates. Other visually similar candidates satisfy the query only in part.

\section{Conclusion}
We introduced FGSC-RSCIR and ARCIR for fine-grained remote sensing composed image retrieval. The Visual Detail Aggregation Module (VDAM) combines global and local features to preserve discriminative details in reference and gallery images. The Text-Guided Composition Module (TGCM) integrates instruction-relevant evidence from reference and edited images into a contextual pseudo-word that complements the reference and direct-text features. ARCIR pairs real remote sensing references with independently edited targets, using alternative edits of the same scene as challenging distractors. Cumulative ablations support the complementary roles of both modules, and gains persist across tested editors and gallery sizes. The editing-free variant offers faster inference, while the full model achieves the highest Recall and MRR among the compared methods on ARCIR, PatternCIR, and xView2-CIR.

\section*{LLM Usage Statement}
OpenAI's ChatGPT was used as an assistive tool to refine author-produced content, including manuscript writing and editing, related work and citations, code and implementation, experimental descriptions and analysis, figures and visual materials, data-related procedures, and the presentation of research ideas and conclusions. All AI-assisted suggestions were reviewed and verified by the authors. The authors retain full responsibility for the research methodology, experimental results, scientific claims, and all submitted content.
\raggedbottom
\begingroup
\makeatletter
\setlength{\@dblfptop}{0pt}
\setlength{\@dblfpsep}{20pt}
\makeatother
\endgroup
\makeatletter
\global\@colroom\@colht
\global\vsize\@colht
\makeatother
{
    \small
    \raggedbottom
    \bibliographystyle{ieeenat_fullname}
    \bibliography{main}
    \clearpage
}
\flushbottom

\clearpage
\setcounter{page}{1}
\maketitlesupplementary

\appendix
\begingroup
\renewcommand{\arraystretch}{0.95}
\section{Datasets and Group Abbreviations}
\label{app:datasets}
\label{app:dataset_stats}
\label{app:group_abbreviations}

We describe the image--caption data used for adapter learning and the three composed retrieval benchmarks.
Table~\ref{tab:dataset_stats} summarizes the evaluation sets.
The following tables report group sizes and define every two-letter abbreviation used in Figure~\ref{fig:radar_groups}.
Query counts are reported separately for each grouping axis.
Each query belongs to one scene or event group and one attribute or disaster-type group.

\begin{table}[htbp]
    \centering
    \small
    \caption{Test queries and full-gallery sizes used in our evaluation.}
    \label{tab:dataset_stats}
    \begin{tabular}{lrr}
        \toprule
        \rowcolor{tableheader}
        Dataset & Queries & Gallery images \\
        \midrule
        ARCIR & 1,000 & 1,200 \\
        PatternCIR & 2,645 & 2,564 \\
        xView2-CIR & 291 & 582 \\
        \bottomrule
    \end{tabular}
\end{table}

\subsection{ARCIR}
\label{app:arcir_data}

Attribute-guided Remote-sensing Composed Image Retrieval (ARCIR) contains 200 reference images from ten RSITMD scene categories and 1,000 edited target images.
Each reference has five targets associated with distinct modification instructions, yielding 1,000 queries over a gallery of 1,200 images.
The modifications cover six attributes across the dataset.
Table~\ref{tab:arcir_groups} summarizes scene sizes, and Table~\ref{tab:attribute_abbreviations} reports attribute counts.
The construction procedure is detailed in Appendix~\ref{app:arcir}.

\begin{table}[htbp]
    \centering
    \footnotesize
    \setlength{\tabcolsep}{3pt}
    \caption{ARCIR scene statistics and radar abbreviations.}
    \label{tab:arcir_groups}
    \begin{tabularx}{\linewidth}{@{}l>{\raggedright\arraybackslash}Xrr@{}}
        \toprule
        \rowcolor{tableheader}
        Abbr. & Full scene name & Queries & Gallery \\
        \midrule
        \textbf{\underline{AP}} & Airport & 100 & 120 \\
        \textbf{\underline{BF}} & Baseball field & 100 & 120 \\
        \textbf{\underline{BR}} & Bridge & 100 & 120 \\
        \textbf{\underline{DR}} & Dense residential & 100 & 120 \\
        \textbf{\underline{IA}} & Industrial area & 100 & 120 \\
        \textbf{\underline{PL}} & Parking lot & 100 & 120 \\
        \textbf{\underline{PG}} & Playground & 100 & 120 \\
        \textbf{\underline{PT}} & Port & 100 & 120 \\
        \textbf{\underline{SD}} & Stadium & 100 & 120 \\
        \textbf{\underline{ST}} & Storage tanks & 100 & 120 \\
        \midrule
        \multicolumn{2}{l}{Total} & 1,000 & 1,200 \\
        \bottomrule
    \end{tabularx}
\end{table}

\subsection{PatternCIR}
\label{app:patterncir_data}

PatternCIR evaluates composed retrieval with a reference image and a natural-language modification.
Its queries require matching the requested object or attribute while retaining relevant reference content.
Our evaluated test split contains 2,645 queries and 2,564 gallery images across 19 scenes and six modification attributes.
Table~\ref{tab:patterncir_groups} reports scene sizes and abbreviations.
Attribute counts are given in Table~\ref{tab:attribute_abbreviations}.

\begin{table}[htbp]
    \centering
    \footnotesize
    \setlength{\tabcolsep}{3pt}
    \caption{PatternCIR scene statistics and radar abbreviations.}
    \label{tab:patterncir_groups}
    \begin{tabularx}{\linewidth}{@{}l>{\raggedright\arraybackslash}Xrr@{}}
        \toprule
        \rowcolor{tableheader}
        Abbr. & Full scene name & Queries & Gallery \\
        \midrule
        \textbf{\underline{AP}} & Airplane & 150 & 141 \\
        \textbf{\underline{BC}} & Basketball court & 145 & 132 \\
        \textbf{\underline{BR}} & Bridge & 95 & 104 \\
        \textbf{\underline{CR}} & Closed road & 160 & 146 \\
        \textbf{\underline{CW}} & Crosswalk & 165 & 143 \\
        \textbf{\underline{DR}} & Dense residential & 155 & 142 \\
        \textbf{\underline{FT}} & Ferry terminal & 140 & 143 \\
        \textbf{\underline{HB}} & Harbor & 155 & 148 \\
        \textbf{\underline{IN}} & Intersection & 155 & 146 \\
        \textbf{\underline{NH}} & Nursing home & 160 & 148 \\
        \textbf{\underline{OP}} & Overpass & 140 & 134 \\
        \textbf{\underline{PL}} & Parking lot & 135 & 133 \\
        \textbf{\underline{PS}} & Parking space & 120 & 131 \\
        \textbf{\underline{RV}} & River & 85 & 95 \\
        \textbf{\underline{SR}} & Sparse residential & 155 & 140 \\
        \textbf{\underline{ST}} & Storage tank & 120 & 128 \\
        \textbf{\underline{SP}} & Swimming pool & 165 & 147 \\
        \textbf{\underline{TC}} & Tennis court & 125 & 132 \\
        \textbf{\underline{WT}} & Wastewater treatment plant & 120 & 131 \\
        \midrule
        \multicolumn{2}{l}{Total} & 2,645 & 2,564 \\
        \bottomrule
    \end{tabularx}
\end{table}

\subsection{xView2-CIR}
\label{app:xview2_data}

xView2-CIR pairs a pre-disaster reference image with a textual request for a post-event state.
Retrieval requires identifying the reference location together with the requested disaster condition.
Our evaluation uses 291 queries and a gallery of 582 pre- and post-disaster images from ten events.
Table~\ref{tab:xview2_events} reports the event groups, and Table~\ref{tab:xview2_disasters} lists the six disaster types.

\begin{table}[htbp]
    \centering
    \footnotesize
    \setlength{\tabcolsep}{3pt}
    \caption{xView2-CIR event statistics and radar abbreviations.}
    \label{tab:xview2_events}
    \begin{tabularx}{\linewidth}{@{}l>{\raggedright\arraybackslash}Xrr@{}}
        \toprule
        \rowcolor{tableheader}
        Abbr. & Full event name & Queries & Gallery \\
        \midrule
        \textbf{\underline{GV}} & Guatemala volcano & 4 & 8 \\
        \textbf{\underline{FL}} & Hurricane Florence & 39 & 78 \\
        \textbf{\underline{HV}} & Hurricane Harvey & 50 & 100 \\
        \textbf{\underline{MT}} & Hurricane Matthew & 8 & 16 \\
        \textbf{\underline{MI}} & Hurricane Michael & 50 & 100 \\
        \textbf{\underline{ME}} & Mexico earthquake & 5 & 10 \\
        \textbf{\underline{MF}} & Midwest flooding & 28 & 56 \\
        \textbf{\underline{PT}} & Palu tsunami & 9 & 18 \\
        \textbf{\underline{SR}} & Santa Rosa wildfire & 13 & 26 \\
        \textbf{\underline{SC}} & Southern California fire & 85 & 170 \\
        \midrule
        \multicolumn{2}{l}{Total} & 291 & 582 \\
        \bottomrule
    \end{tabularx}
\end{table}

\begin{table}[htbp]
    \centering
    \footnotesize
    \setlength{\tabcolsep}{5pt}
    \caption{xView2-CIR disaster types and their query counts.}
    \label{tab:xview2_disasters}
    \begin{tabular}{llr}
        \toprule
        \rowcolor{tableheader}
        Abbr. & Full disaster type & Queries \\
        \midrule
        \textbf{\underline{EQ}} & Earthquake & 5 \\
        \textbf{\underline{FR}} & Fire & 98 \\
        \textbf{\underline{FL}} & Flood & 28 \\
        \textbf{\underline{HU}} & Hurricane & 147 \\
        \textbf{\underline{TS}} & Tsunami & 9 \\
        \textbf{\underline{VO}} & Volcano & 4 \\
        \midrule
        \multicolumn{2}{l}{Total} & 291 \\
        \bottomrule
    \end{tabular}
\end{table}

\subsection{RSITMD}
\label{app:rsitmd_data}

RSITMD contains 4,743 remote sensing images from 32 scene categories.
Each image has five descriptions, giving 23,715 image--caption pairs.
The descriptions cover object attributes, scene context, and spatial relations.
Its training partition supplies the image--caption supervision for adapter learning described in Section~\ref{sec:training}.

\subsection{Modification Attributes}
\label{app:attribute_labels}

Table~\ref{tab:attribute_abbreviations} defines the six attribute abbreviations used for ARCIR and PatternCIR and reports their test-query counts.

\begin{table}[htbp]
    \centering
    \footnotesize
    \setlength{\tabcolsep}{3pt}
    \caption{Attribute abbreviations and query counts in the two attribute-based benchmarks.}
    \label{tab:attribute_abbreviations}
    \begin{tabularx}{\linewidth}{@{}l>{\raggedright\arraybackslash}Xrr@{}}
        \toprule
        \rowcolor{tableheader}
        Abbr. & Full attribute name & ARCIR & PatternCIR \\
        \midrule
        \textbf{\underline{CO}} & Color & 200 & 600 \\
        \textbf{\underline{CT}} & Context & 180 & 235 \\
        \textbf{\underline{DE}} & Density & 100 & 310 \\
        \textbf{\underline{EX}} & Existence & 180 & 550 \\
        \textbf{\underline{QT}} & Quantity & 160 & 385 \\
        \textbf{\underline{SH}} & Shape & 180 & 565 \\
        \midrule
        \multicolumn{2}{l}{Total} & 1,000 & 2,645 \\
        \bottomrule
    \end{tabularx}
\end{table}

\endgroup

\FloatBarrier
\section{Construction Details of ARCIR}
\label{app:arcir}

\subsection{Overview and Reference Selection}
ARCIR contains 200 real references, five independently edited targets per reference, and 1,000 queries over 1,200 images. All families belong to one test split, with no training or validation partition.

The ten RSITMD scenes listed in Table~\ref{tab:arcir_groups} each contribute 20 references and 100 queries. After removing empty and duplicate captions per image, candidates within each scene are sorted in descending lexicographic order by
\begin{equation}
\bigl(n_{\mathrm{cap}}(I),\ b(I),\ h(\mathrm{name}(I))\bigr),
\end{equation}
where $n_{\mathrm{cap}}$ counts unique nonempty descriptions, $b$ is file size in bytes, and $h$ is the SHA-256 filename digest. The first 20 images are retained. This deterministic heuristic is not a learned visual-quality assessment. Limited manual adjustments followed: for example, the sixth baseball-field reference was replaced with the unused RSITMD image \texttt{baseballfield\_736.tif}, and its source filename and descriptions were updated in the manifest. Source descriptions are retained for provenance and are distinct from retrieval instructions.

\subsection{Modification Taxonomy}
Table~\ref{tab:arcir_edit_types} defines six modification types. Each scene uses five, with one instruction per type reused across its 20 references: 50 distinct instructions yield 1,000 queries. Attributes are imbalanced because scenes select different type subsets.

\begin{table}[t]
\centering\small
\caption{ARCIR modification taxonomy and query counts.}
\label{tab:arcir_edit_types}
\begin{tabular}{llr}
\toprule
\rowcolor{tableheader}Type & Primary change & Queries\\
\midrule
Existence & Object or facility presence & 180\\
Quantity & Number of objects & 160\\
Context & Surrounding scene content & 180\\
Shape & Geometry or spatial layout & 180\\
Color & Surface color or appearance & 200\\
Density & Spatial concentration & 100\\
\midrule
Total & & 1,000\\
\bottomrule
\end{tabular}
\end{table}

For airports, the five instructions request adding parked airplanes beside the runway, reducing visible airplanes to one, changing the surroundings to dense urban development, replacing a straight secondary taxiway with a curved one, and changing dark asphalt surfaces to light concrete. The short instruction becomes the retrieval caption. Some edits affect related properties: the concrete instruction changes both color and material appearance but is categorized as a color edit.

\subsection{Independent Generation and Standardization}
Instructions are specified before generation. For reference $R_i$ and scene-specific instruction $m_{s(i),k}$, each target is generated independently as
\begin{equation}
T_{i,k}=\mathcal G(R_i,m_{s(i),k},\mathcal C),\quad k\in\{1,\ldots,5\},
\end{equation}
where $\mathcal C$ requests an overhead viewpoint, preservation of broad scene identity and unrelated content, a recognizable primary change, and no added labels, borders, or watermarks. All targets use the original reference, without accumulated edits.

The generation queue records all identifiers, scene/type, instruction, paths, format, and status. Codex's built-in image editor receives PNG previews of reference TIFFs with the instruction and preservation constraints. Expansion retained 800 existing target identifiers and added 200 tasks. Test consolidation preserved every reference--instruction--target relationship.

Generated PNGs are matched to queue entries by target identifier. Ingestion converts each target to $256\times256$ RGB with high-quality bicubic interpolation and stores it as a 24-bit TIFF under its designated filename. This is the standardized dataset resolution, not the native generation resolution. Final TIFFs are converted to PNG for release, with targets grouped by modification type and scene and references stored separately. The available tool records do not specify the underlying generation checkpoint, random seeds, or sampling parameters, so they support reconstruction of the workflow but not exact pixel-level regeneration.

\subsection{Annotations and Full-Gallery Evaluation}
Each record stores $(R_i,m_{s(i),k},T_{i,k})$, its identifiers, scene, modification type, and the designated target. For a reference, the related target group is $\mathcal T_i=\{T_{i,1},\ldots,T_{i,5}\}$. Only $T_{i,k}$ is positive for instruction $k$; the other four variants are related distractors. Source-style records retain a six-image group containing the reference and five targets. A second representation excludes the reference and records the target position with a one-based index. The groups do not restrict retrieval: evaluation ranks the full gallery excluding the current reference.

The PatternCIR-compatible release contains \texttt{metadata.json}, \texttt{annotations/image\_index.json}, \texttt{annotations/records.json}, \texttt{annotations/records\_5way.json}, \texttt{annotations/splits.json}, and the \texttt{images/} directory. These record statistics, paths, annotations, target groups, and test membership.

\subsection{Validation and Limitations}
Structural checks verify image existence, file headers, dimensions, unique image/query identifiers, and agreement between annotation paths and image files. They also require five distinct targets per reference, membership of the positive in its target group, and consistency between the target position and stored ordering. These checks establish file and annotation integrity. Reference inspection and individual corrections were performed, but the records do not establish exhaustive image-by-image semantic verification. Generated targets may deviate from the intended edit, alter unrelated content, or exhibit generation-specific appearance. ARCIR therefore evaluates composition with real references and generated targets; performance should be interpreted alongside the other benchmarks.

\FloatBarrier
\section{TGCM Implementation Details}
\label{app:tgcm_details}

We implement TGCM using the publicly released Context-I2W mapping network and keep its pretrained parameters frozen.
The inherited components include the text projection and visual selector, learned context latents, cross-attention and feed-forward blocks, global/local projection pathways, and local fusion gate.
The adapter is inserted after each cross-attention residual and before the feed-forward residual, with independent parameters in each block.

In each cross-attention block, normalized latents provide queries, while normalized conditioned patches and latents are concatenated to provide keys and values.
The final latents undergo output LayerNorm and mean pooling.
The global and pooled local features then pass through their respective LayerNorm, projection, and multilayer perceptron pathways $F_g$ and $F_l$ before the gated sum in \cref{eq:pseudo-word}.

Within the adapter, the general path applies LayerNorm, a down-projection, ReLU, an up-projection, and scale $s_r$ to obtain $R_i(Z)$.
The text-guided path applies separate LayerNorm and linear projections to $h$ and $x_p$ to obtain $q_i^t$ and $k_{i,p}$ in \cref{eq:text-local-pooling}.
Its weighted patch feature $u_i$ passes through LayerNorm and a bottleneck with ReLU and scale $s_l$.
A sigmoid gate from the normalized text condition modulates this result to produce $U_i$, which is broadcast to all $K$ latents.

The context extractor uses $D=6$ blocks and $K=4$ latents.
The general and text-guided local paths have bottleneck widths of 128 and $d_b=32$ and residual scales $s_r=0.1$ and $s_l=0.05$, respectively.
The local pooling temperature is $\tau_t=0.2$, and both adapter paths use zero-initialized up-projections.

\section{Additional Experimental Details}
\label{app:exp_details}

\subsection{Evaluation Protocol}

Gallery counts include references; xView2-CIR therefore ranks 581 candidates per query. Scores are percentages; bold marks all tied maxima. OSrCIR and G-MIXER use local Qwen2.5-VL-7B-Instruct instead of GPT-4o.

\subsection{Implementation and Analysis Settings}
\label{app:exp_settings}
VDAM uses $\ell=18$, $\eta=0.10$, and $\alpha=0.5$. The general residual path and text-guided local path each train for 10 epochs at $3\times10^{-6}$ and $3\times10^{-5}$, respectively, with checkpoint selection on RSITMD validation data. FLUX.2-klein-9B generates $512\times512$ edits. The layer sweep selects from blocks 1--24 and pools final-layer descriptors; shading marks layers retaining at least 98\% of each dataset's peak MRR.

Gallery expansion appends 1,000, 5,000, or 10,000 RS5M distractors from nested prefixes of a fixed ordered pool, without captions. Queries, original gallery features, targets, and reference exclusion remain fixed. Each baseline uses its own zero-distractor control, including paired re-encoding controls where identified in the exported records.

In Table~3, ARCIR and xView2-CIR used eight shards with repeated editor loading; excluding it, Ours (FLUX.2-klein-9B) takes 1,466.03 s (ARCIR), 3,751.05 s (PatternCIR), and 444.90 s (xView2-CIR).
\clearpage
\onecolumn
\section{Qualitative Retrieval Comparisons}
\label{sec:qualitative_supplement}
\subsection{Failure Cases Across Benchmarks}
Figure~\ref{fig:qualitative_failure} shows Top5 misses for the default configuration alongside all seven baselines. The examples expose remaining difficulty in matching an infield color change, the pool and its surrounding context, and the correct post-fire scene, even when retrieved candidates share the scene category or requested appearance. At least one baseline retrieves the annotated target in each case.

\begin{center}
\includegraphics[width=\textwidth]{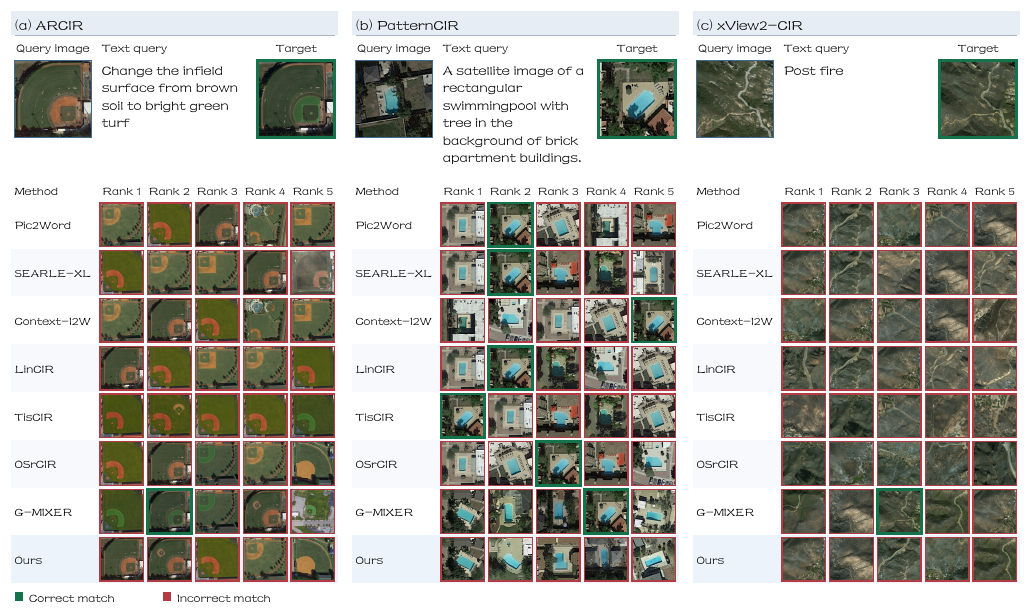}
\captionsetup{hypcap=false}\captionof{figure}{Ours misses targets retrieved by competing methods. Panels show ARCIR, PatternCIR, and xView2-CIR with the same query information, method order, and native Top5 format as Figure~\ref{fig:qualitative_success}. At least one baseline retrieves the target in each example. Green marks exact targets and red marks other candidates.}
\label{fig:qualitative_failure}
\end{center}

Figures~\ref{fig:qual_arcir_1}--\ref{fig:qual_xview_2} show all twelve selected queries, including Figures~\ref{fig:qualitative_success} and~\ref{fig:qualitative_failure}: two Top5 hits and two misses per dataset. Each pair places a successful query on the left and a failed query on the right, with at least one baseline showing the opposite outcome. Panels preserve the query instructions, native Top5 order, and all eight methods. Green frames mark exact annotated targets; red frames mark other candidates. These selected cases illustrate behavior and do not estimate overall success rates.

\clearpage
\subsection{ARCIR: Related Edited Targets}
\begin{center}
\includegraphics[page=1,width=\textwidth]{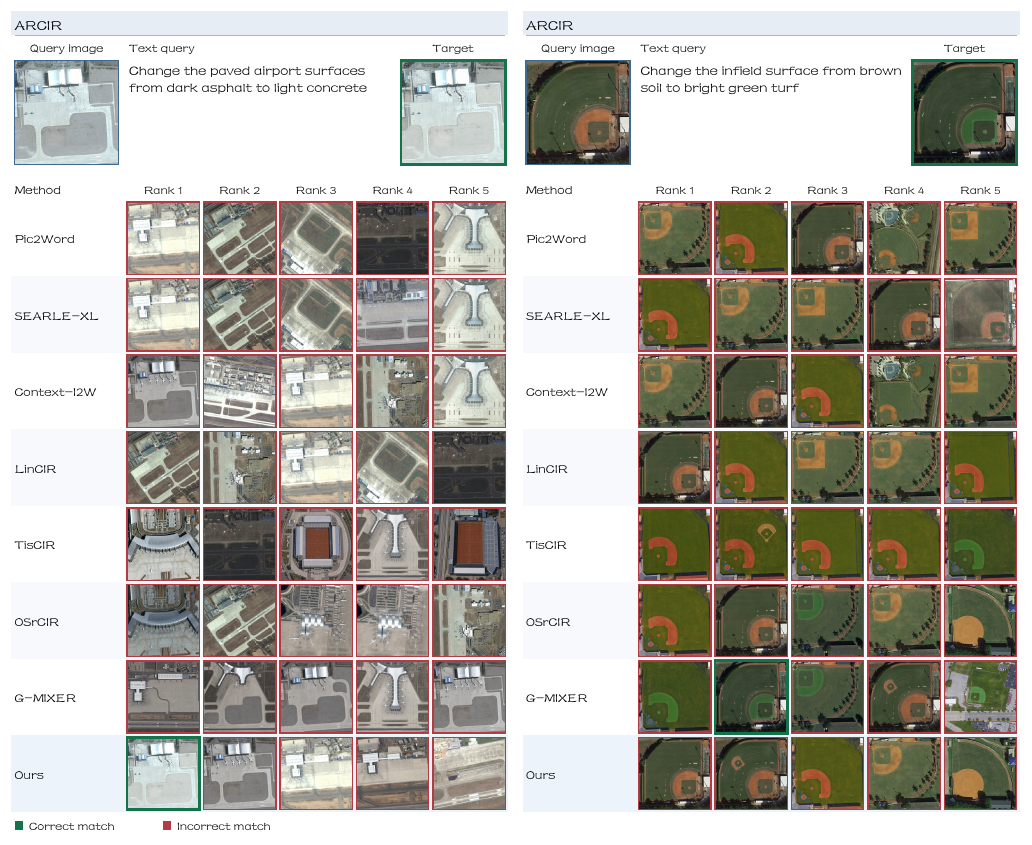}
\captionsetup{hypcap=false}\captionof{figure}{Ours succeeds on Query 805 but misses Query 102. ARCIR examples with native target ranks 1 and 12, respectively. At least one baseline has the opposite Top5 outcome in each panel. All eight methods retain their native candidate order and exact-target labels.}
\label{fig:qual_arcir_1}
\end{center}
\clearpage
\subsection{ARCIR: Reference Content and Local Changes}
\begin{center}
\includegraphics[page=2,width=\textwidth]{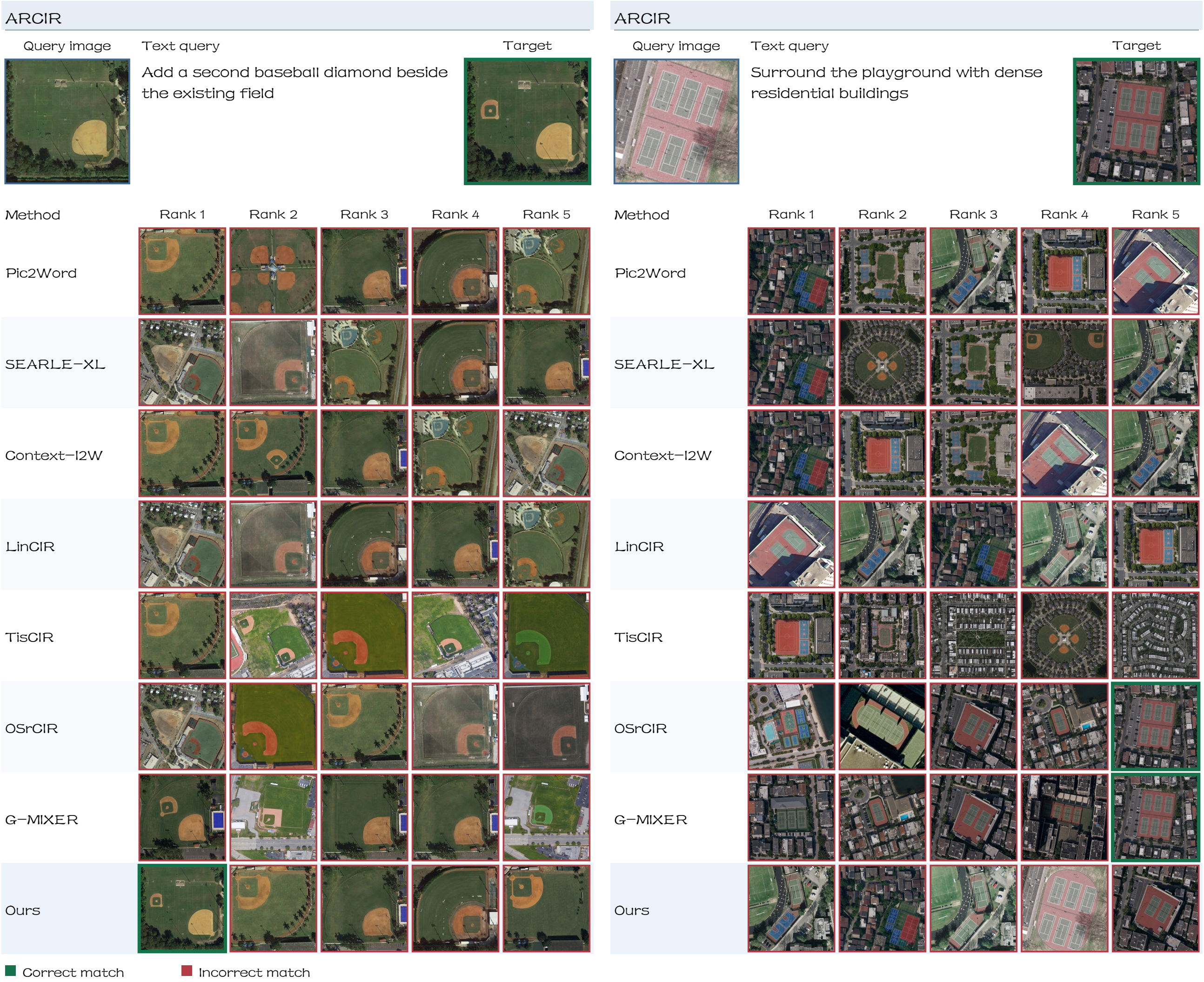}
\captionsetup{hypcap=false}\captionof{figure}{Ours succeeds on Query 121 but misses Query 552. ARCIR examples with native target ranks 1 and 6, respectively. The failure panel retains successful baseline retrievals alongside other misses. Green frames indicate the annotated target at its original position.}
\label{fig:qual_arcir_2}
\end{center}
\clearpage
\subsection{PatternCIR: Context and Object Changes}
\begin{center}
\includegraphics[page=3,width=\textwidth]{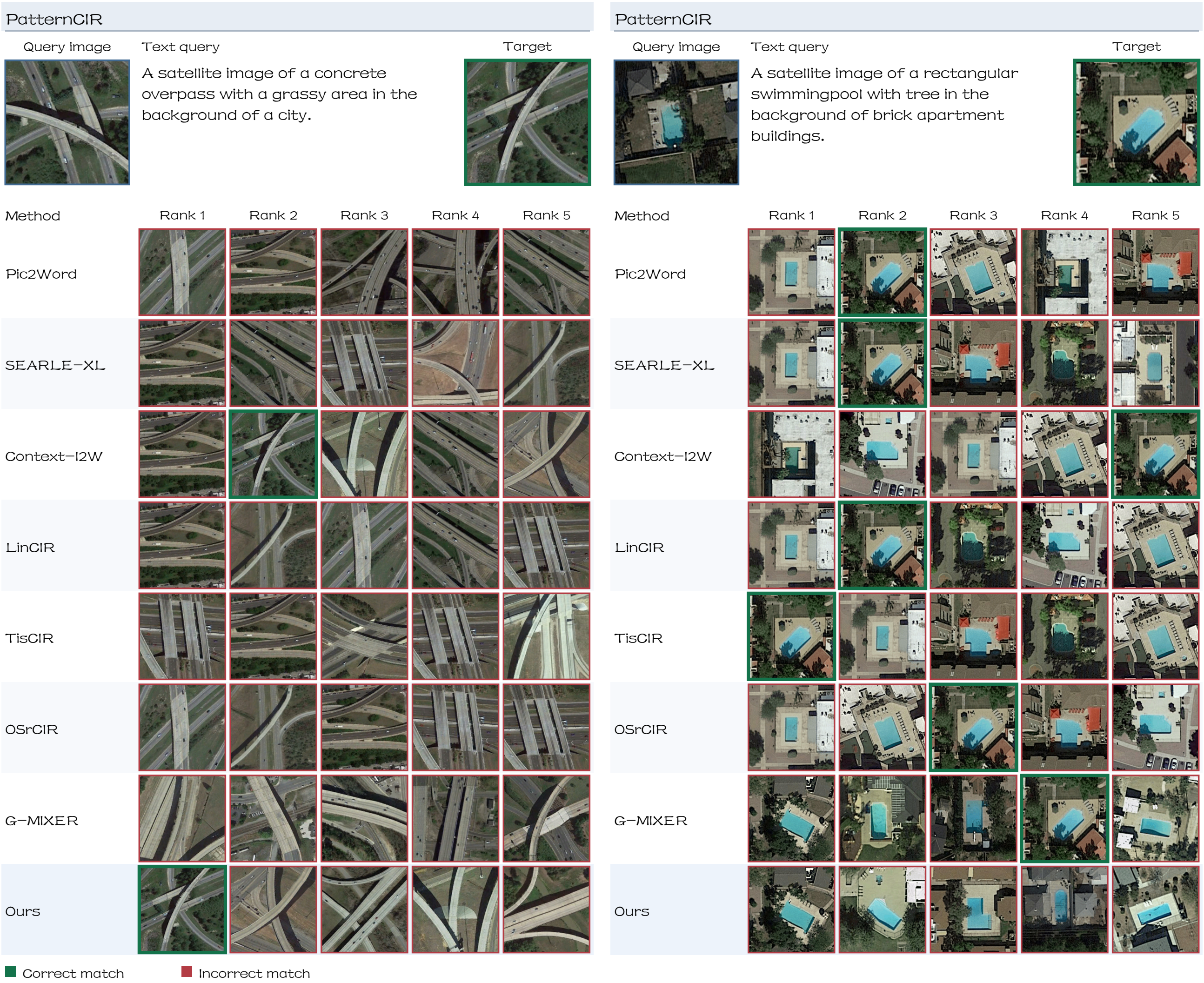}
\captionsetup{hypcap=false}\captionof{figure}{Ours succeeds on Query 476 but misses Query 1180. PatternCIR examples with native target ranks 1 on the left and 8 on the right. All eight methods and their original Top5 ordering are retained. Green marks exact targets; red marks other candidates.}
\label{fig:qual_pattern_1}
\end{center}
\clearpage
\subsection{PatternCIR: Attribute-Sensitive Matching}
\begin{center}
\includegraphics[page=4,width=\textwidth]{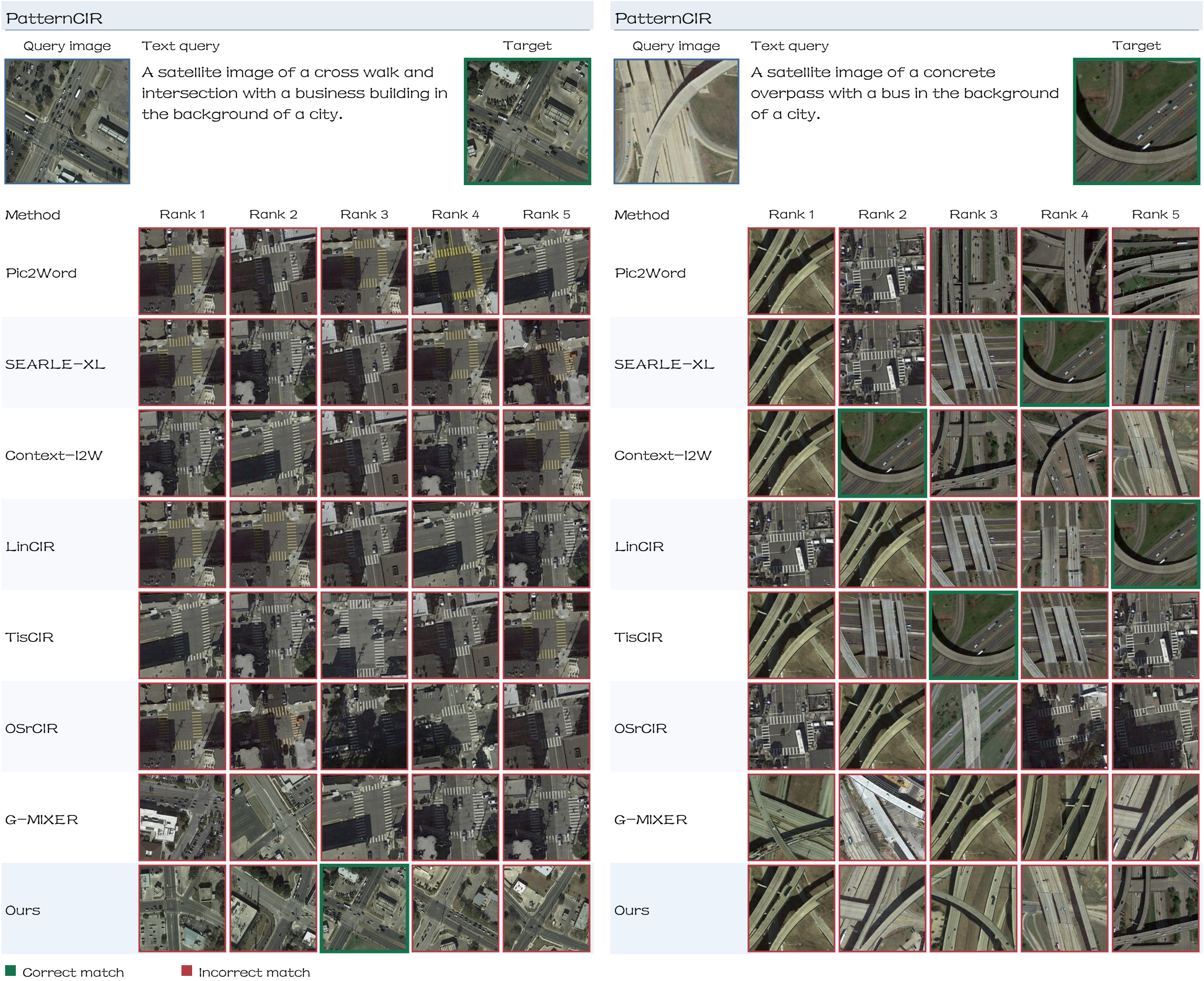}
\captionsetup{hypcap=false}\captionof{figure}{Ours succeeds on Query 876 but misses Query 428. PatternCIR examples with native target ranks 3 and 22, respectively. The left query is a Top5 hit despite not ranking the target first. All competing results and their native candidate order are retained.}
\label{fig:qual_pattern_2}
\end{center}
\clearpage
\subsection{xView2-CIR: Location and Disaster State}
\begin{center}
\includegraphics[page=5,width=\textwidth]{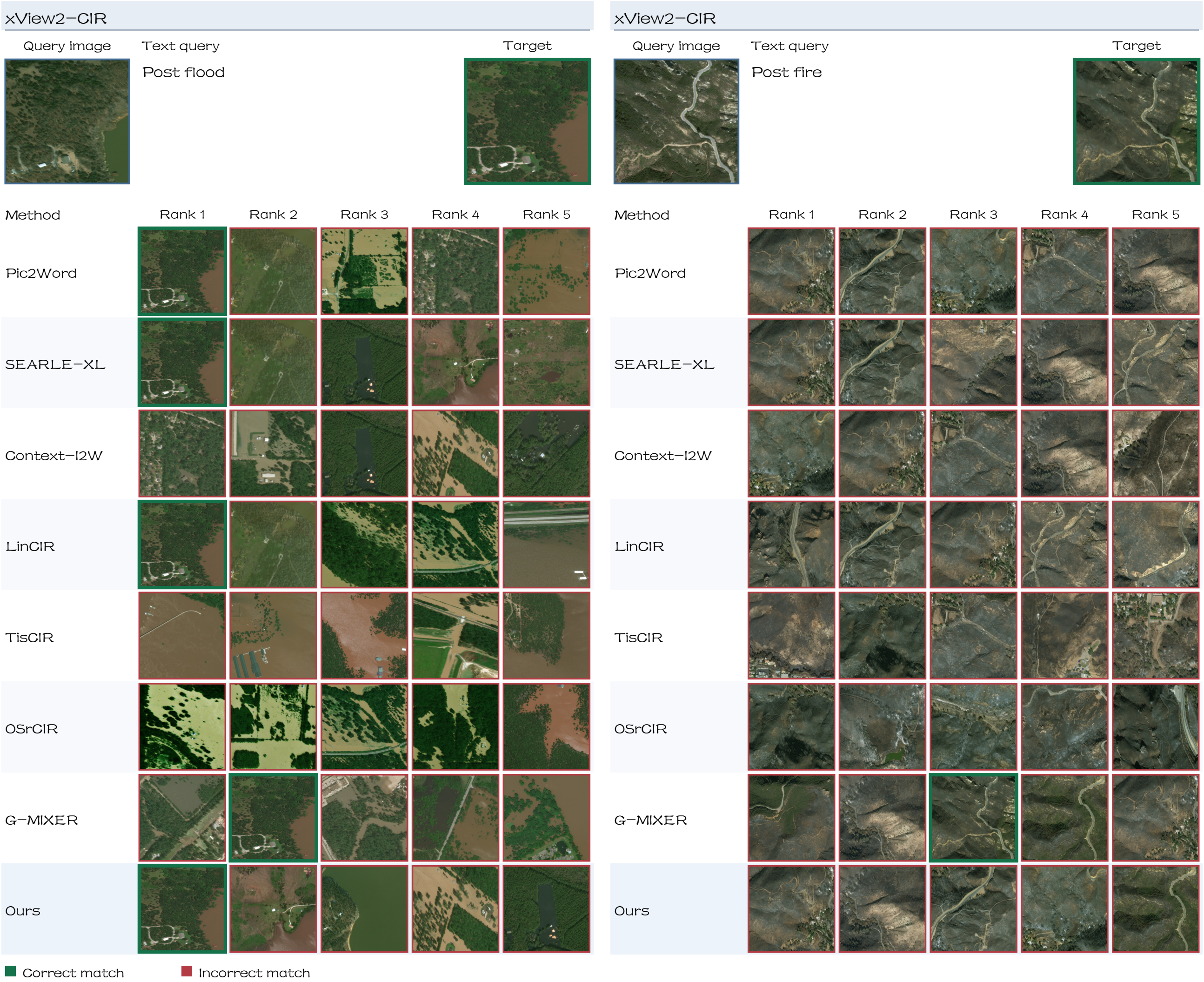}
\captionsetup{hypcap=false}\captionof{figure}{Ours succeeds on Query 113 but misses Query 49. xView2-CIR examples with native target ranks 1 and 45, respectively. All eight methods use the same query image and query text, while the separate target is shown only for evaluation.}
\label{fig:qual_xview_1}
\end{center}
\clearpage
\subsection{xView2-CIR: Additional Hit and Miss Cases}
\begin{center}
\includegraphics[page=6,width=\textwidth]{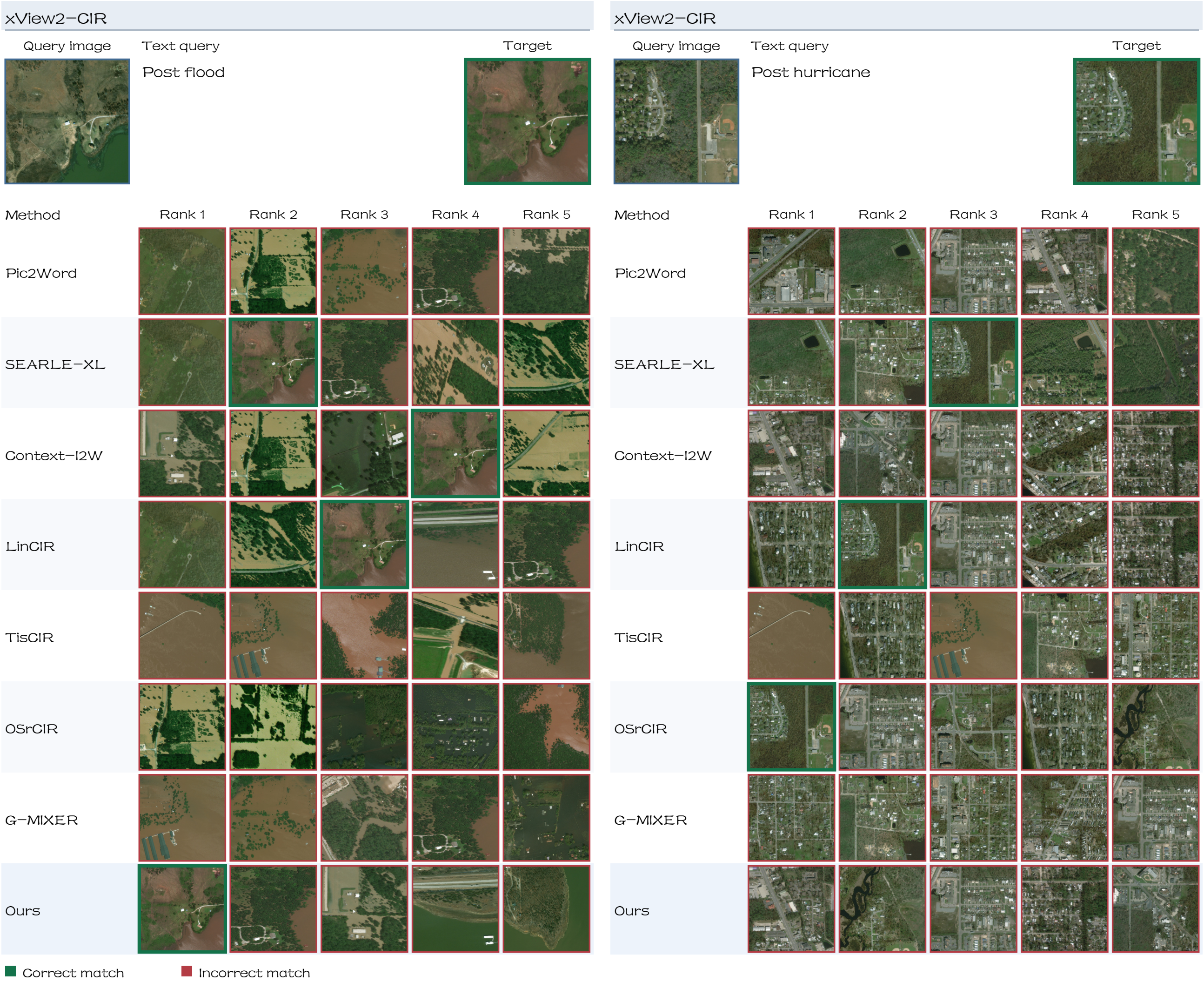}
\captionsetup{hypcap=false}\captionof{figure}{Ours succeeds on Query 129 but misses Query 241. xView2-CIR examples with native target ranks 1 and 13, respectively. Baselines with matching or contrasting outcomes remain in the comparison. Green marks exact annotated targets; red marks other retrieved images.}
\label{fig:qual_xview_2}
\end{center}
\clearpage
\section{Qualitative Image Editing}
\label{sec:qualitative_editing}
Figure~\ref{fig:qualitative_editing} contrasts manually selected good and poor FLUX.2-klein-9B edits. Each dataset contributes two good edits associated with Top5 hits and two poor edits associated with Top5 misses. Targets are shown only for evaluation. This selection illustrates possible links between editing quality and retrieval outcomes; it does not isolate editing as the sole cause of success or failure.

\begin{center}
\includegraphics[width=\textwidth]{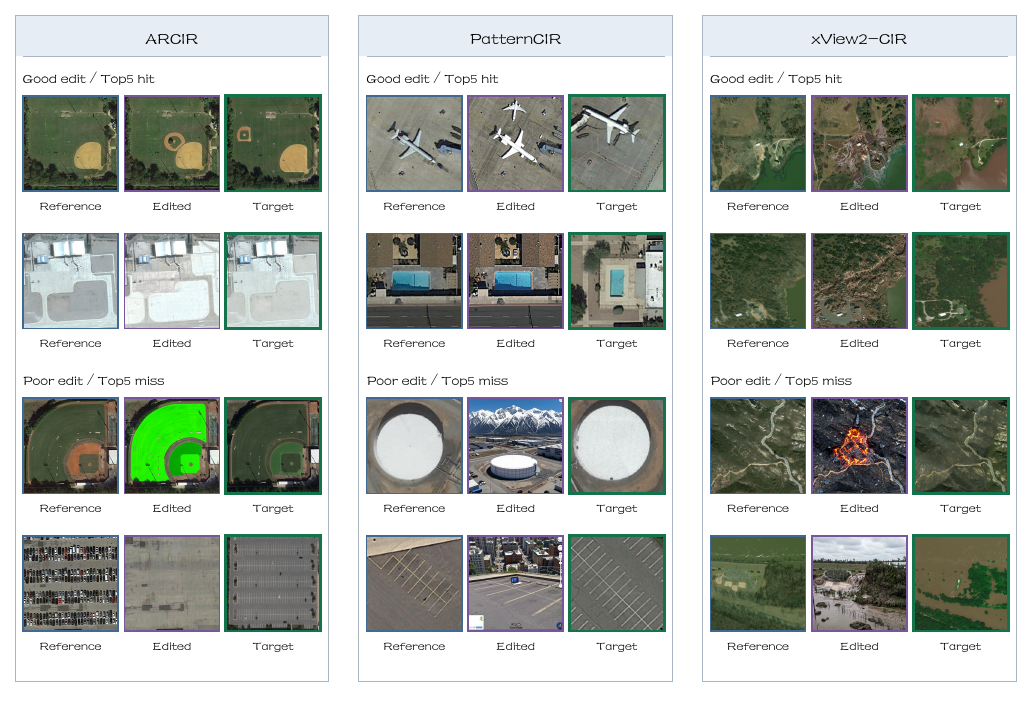}
\captionsetup{hypcap=false}
\captionof{figure}{Editing examples across three datasets. Each panel contains two good edits above two poor edits, with reference, edited image, and annotated target in each row. Poor edits include viewpoint changes, excessive recoloring, loss of local detail, and disaster-scene artifacts. Green frames identify targets.}
\label{fig:qualitative_editing}
\end{center}

\subsection{Interpreting Editing Errors}
The examples show two complementary requirements for a useful visual hypothesis: realizing the requested modification and retaining reference-specific context. A visible change alone does not guarantee that the edited image preserves the location, geometry, or small objects needed to distinguish the target. TGCM conditions reference/edit evidence on the original instruction, while the final query also retains the enhanced reference and direct-text features. Nevertheless, these branches cannot guarantee recovery when the available visual evidence is ambiguous or the requested change is represented poorly. The quantitative editor comparison in Figure~\ref{fig:editor_comparison} evaluates this behavior across all queries; the selected panels provide concrete examples of the remaining limitations.

\end{document}